\pdfoutput=1
\documentclass{article}

\usepackage[preprint]{neurips_2025}
\usepackage{float}
\usepackage{graphicx}
\usepackage[utf8]{inputenc}
\usepackage[T1]{fontenc}
\usepackage{url}
\usepackage{booktabs}
\usepackage{amsfonts}
\usepackage{amsmath}
\usepackage{nicefrac}
\usepackage{microtype}
\usepackage{xcolor}
\usepackage[linkbordercolor=teal,citebordercolor=teal,urlbordercolor=teal]{hyperref}
\usepackage{multirow}

\title{Forgedit-XL: Selective Cross-Attention Forgetting from Noised Latents for Text-Guided Image Editing}

\author{Shansi Han \\
Guangdong University of Technology \\
 \And 
  Richard Qi \\
  VIVO \\
  \And
  Chongji Chang \\
  Guangdong University of Technology \\
}

\begin{document}

\maketitle

\begin{abstract}
Text-guided image editing requires modifying an input image according to complex textual instructions while faithfully preserving unedited regions and subject identity. In this paper, we present \textbf{Forgedit-XL}, a unified diffusion editing framework built on Stable Diffusion XL (SDXL) that resolves the  tension between reconstruction fidelity and editability. Rather than fine-tuning the full denoising backbone or sampling from uninformative Gaussian noise, Forgedit-XL learns lightweight reference cross-attention projections across all  cross-attention layers of a frozen SDXL UNet, then applies selective cross-attention forgetting at inference by pruning deep intermediate blocks while retaining asymmetric weights across shallow encoder and decoder layers. During reverse diffusion, trajectories are initialized from a noised latent of the source image to anchor spatial layout and steered via per-token vector interpolation between source and target text embeddings. Comprehensive evaluations on TEdBench demonstrate that Forgedit-XL delivers faithful identity retention, precise prompt adherence across various image editing tasks.
\end{abstract}

\section{Introduction}

Text-guided image editing has progressed rapidly with latent diffusion models \citep{firstdiffusion,ddpm,Rombach2021HighResolutionIS,podell2023sdxl} and multimodal generative systems \citep{gpt4o,gpt5}. Given a single source photograph and a target text description, an ideal editor must synthesize plausible new geometry, poses, and interactions requested by the prompt without distorting the subject's identity or altering unrelated scene content.

Despite strong visual realism in modern backbones, existing paradigms still struggle with three  failure modes:
\begin{enumerate}
\item \textbf{Overfitting and Rigidity:} Methods that adapt the full denoising network to reconstruct a single source image often memorize its exact spatial layout, causing non-rigid edits (such as changing posture, viewpoint, or non-rigid style transformation) to collapse back toward the original silhouette.
\item \textbf{Identity  Drifting:} Relaxing reconstruction constraints or starting reverse diffusion from pure Gaussian noise restores editability, but frequently alters fine facial features, clothing patterns, appearance cues.
\item \textbf{Content Leakage} Injecting dense visual features uniformly across every layer of a deep denoising UNet creates content invasion, where source visual tokens overpower target text tokens and leave the requested edit incomplete.
\end{enumerate}

To overcome these limitations, we propose \textbf{Forgedit-XL} which improved sd 1.4 based Forgedit \citep{zhang2023forgedit}, a lightweight text-guided image editing framework designed around the hierarchical representation structure of the SDXL \citep{podell2023sdxl} denoising UNet. During reconstruction learning, we keep the pretrained SDXL backbone frozen and insert dedicated learnable key and value projections alongside text cross-attention \citep{vaswani2017attention,zhang2025cdst} across all 70 cross-attention blocks. Crucially, learning across the full hierarchy allows semantic disentanglement to emerge naturally between structural encoder features, bottleneck representations, and appearance-focused decoder features according to UNet Disentanglement Law first discovered by Forgedit \citep{zhang2023forgedit}. At inference, inspired by CDST \citep{zhang2025cdst}, we apply \emph{selective cross-attention forgetting}: we discard the deep intermediate cross-attention branches ($\text{cross\_attention\_list}[14:44]$) while keeping shallow encoder blocks ($[0:14]$) at a restrained weight and decoder blocks ($[44:70]$) at a strong weight. Finally, we initialize diffusion reverse sampling from a noised latent of the source image rather than pure noise, anchoring pixel-aligned layout while steering semantic edits through per-token vector interpolation  in Forgedit-XL's text-image embedding space.

Our main contributions are summarized as follows:
\begin{enumerate}
\item We present \textbf{Forgedit-XL}, a lightweight image editing framework trained from scratch based on SDXL with 13 million text-image pairs via cross-attention learning with selective block-wise forgettings mechanism from Forgedit and CDST.
\item We formulate a noised-latent reverse sampling pipeline coupled with per-token   text-image embedding interpolation, enabling fine-grained control over edit strength and source preservation without sacrificing spatial alignment.
\item We conduct comprehensive experiments  on TEdBench \citep{imagic}, demonstrating strong performance in terms of CLIP score \citep{clip}, LPIPS score \cite{lpips} and FID score \citep{fid}.  
\end{enumerate}

\section{Related Work}

\textbf{Text-Guided Image Editing with Diffusion Models.} Early optimization-based editors established that adapting diffusion models to a single input image enables faithful reconstruction prior to editing. DreamBooth \citep{DBLP:conf/cvpr/RuizLJPRA23} binds a subject instance to a rare token identifier by fine-tuning model weights, while LoRA \citep{DBLP:conf/iclr/HuSWALWWC22} restricts adaptation to low-rank parameter updates. Imagic \citep{imagic} optimizes a  target text embedding, fine-tunes the diffusion model around that embedding, and linearly interpolates between optimized and target embeddings to perform complex non-rigid edits on TEdBench. Fast Imagic \citep{fastimagic} and Forgedit \citep{zhang2023forgedit} substantially reduce editing latency and improve structure-appearance separation through joint optimization, embedding-space vector operations, and parameter forgetting, with follow-up analysis \citep{zhang2024hyper} demonstrating the value of isolating reconstruction settings from inference-time editing controls. Later DiT \citep{dit} based transformers \citep{flux2024,esser2024scaling,h3} boost the performance on image editing \citep{gemini3pro,gpt4o,flux-2-2025,promptroute,labs2025flux,h3image} with scaling law and no longer require test-time finetuning.

\textbf{Hierarchical Disentanglement in Denoising UNets.} Understanding how diffusion blocks separate geometry, semantics, and surface appearance has driven advances across both editing and reference-guided synthesis \citep{zhang2023forgedit,zhang2025cdst}. In particular, CDST \citep{zhang2025cdst} mapped out the 70 cross-attention blocks of SDXL \citep{podell2023sdxl} and demonstrated that training reference projections across the entire UNet before dropping deep intermediate blocks at inference unlocks  disentanglement without content invasion, complemented by DINOv2 \citep{oquab2023dinov2} feature compression and noised prior latents. 
Before diffusion models era, inserting lightweight blocks into frozen or pretrained hierarchical backbones \citep{zhangv4d,slowfast,nonlocal,zhang2022tfcnet,huang20204d,rnnlstm,zhang2020knowledge,wang2016temporal,dosovitskiy2020image} to separate structure, context, and dynamic change was already proved effective in discriminative learning.
Whereas current state-of-the-art reference-conditioning for subject customization \citep{tan2024ominicontrol,gpt4o,gpt5, zhang2025easycontrol,promptroute,gemini3pro} and style transfer \citep{qwenstyle,styleccl,gatys2016preserving,gatys2016image,wang2023styleadapter,styleslot,telestyle,telestylev2,h3restyle} works with tens or hundreds of billions of parameters on DiT \citep{dit,flux2024} with flow matching \citep{flowmatching}, Forgedit-XL targets general image editing with a light-weight adapter trained on  SDXL with 3.5B parameters. 

\section{Method}

In this section, we detail the architecture and inference pipeline of \textbf{Forgedit-XL}. Section~\ref{sec:train} describes decoupled reference cross-attention learning across the SDXL UNet, Section~\ref{sec:forget} introduces selective cross-attention forgetting at inference, and Section~\ref{sec:sampling} presents noised-latent initialization and per-token embedding projection \citep{zhang2024vp}.

\begin{figure*}[!ht]
  \centering
  \includegraphics[width=1\linewidth]{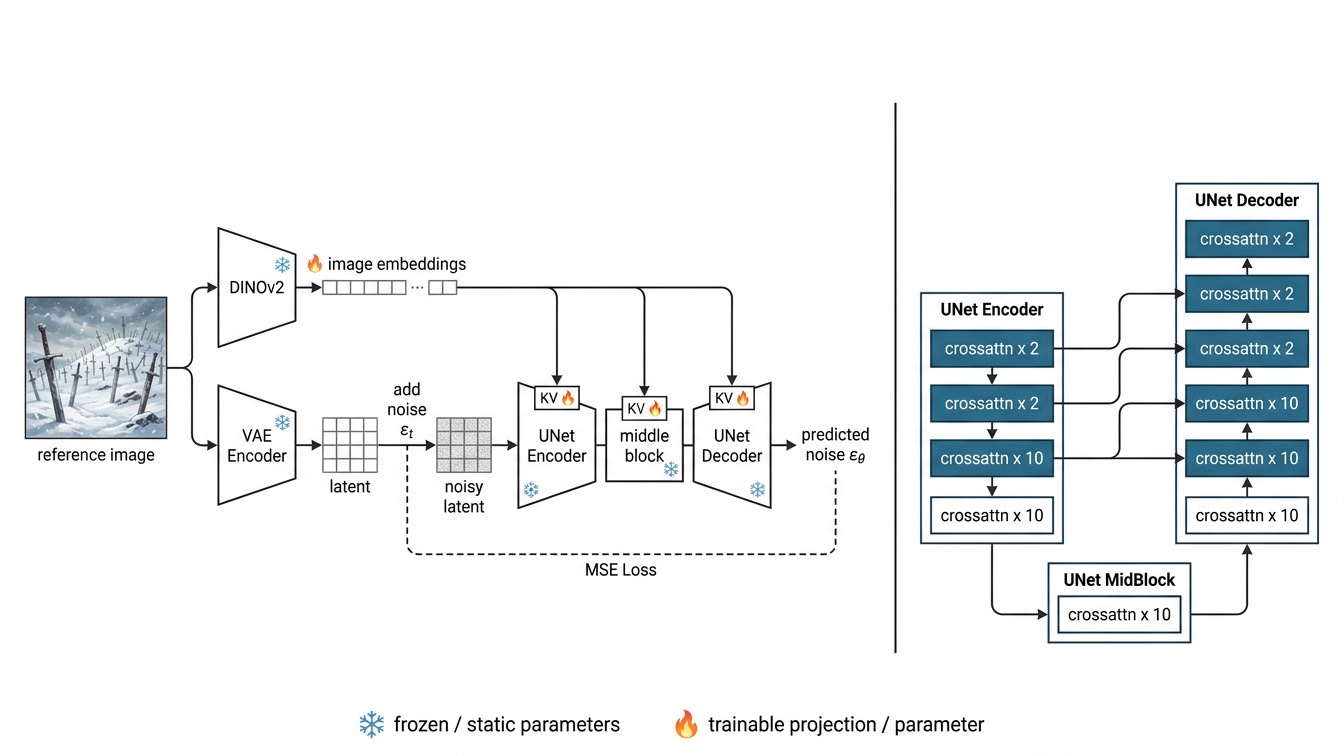}
  \caption{Overview of \textbf{Forgedit-XL}. During reconstruction learning (left), learnable reference projections $(W_r^K, W_r^V)$ are attached to all 70 cross-attention blocks of a frozen SDXL UNet. During editing inference (right), deep intermediate reference branches ($\text{cross\_attention\_list}[14:44]$) are forgotten, remaining blocks use asymmetric weights $(\lambda_{\text{enc}}, \lambda_{\text{dec}})$, and  denoising starts from the noised source latent $X_{t_P}$ guided by projected CLIP text embeddings and DINOV2 image embedding.}
  \label{fig:method}
\end{figure*}

\subsection{Decoupled Reference Cross-Attention Learning}
\label{sec:train}

Given a source image $I_{\text{src}}$ with VAE \citep{vae} latent representation $X_0 = \mathcal{E}(I_{\text{src}})$ and a descriptive source prompt $p_{\text{src}}$, we extract multi-granularity visual tokens $e_r$ using a frozen DINOv2 encoder \citep{oquab2023dinov2} by combining average-pooled shallow features from blocks $5$, $11$, and $17$ (3 tokens) with compressed deep grid and class features from the final block (4 tokens), yielding $e_r \in \mathbb{R}^{7 \times 2048}$ \citep{zhang2025cdst}. 

We keep all pretrained weights of the SDXL denoising UNet \citep{podell2023sdxl} frozen and augment each cross-attention module (\texttt{attn2}) with dedicated learnable linear projections $W_r^K$ and $W_r^V$. Given spatial query features $Q$ from the noisy latent and text key-value projections $K_t, V_t$ derived from SDXL's concatenated dual text-encoder embeddings $e_t \in \mathbb{R}^{L \times 2048}$ \citep{clip,t5}, the augmented cross-attention output is computed as:
\begin{equation}
O = \operatorname{softmax}\!\left(\frac{Q K_t^{\top}}{\sqrt{d}}\right) V_t
  + \lambda_r \operatorname{softmax}\!\left(\frac{Q K_r^{\top}}{\sqrt{d}}\right) V_r,
\label{eq:cross_attn}
\end{equation}
where $K_r = W_r^K e_r$, $V_r = W_r^V e_r$, and $d$ is the per-head channel dimension. Optimization minimizes the standard noise-prediction MSE objective over noisy latents $X_t$ while keeping $\lambda_r = 1.0$ across all 70 cross-attention blocks of SDXL.

\subsection{Selective Cross-Attention Forgetting}
\label{sec:forget}

Retaining reference cross-attention across all 70 blocks during editing over-constrains intermediate semantic representations and induces content invasion, causing generated images to copy the source pose and structure verbatim. Conversely, restricting training to a subset of blocks does not work either and  diminishes the  disentanglement of    layout and appearance \citep{zhang2023forgedit,zhang2025cdst}. We therefore train across the full set of 70 blocks and applies layer-selective forgetting at inference by assigning block-dependent scaling factors $\lambda_r(i)$ for block index $i \in \{0, \dots, 69\}$:
\begin{equation}
\lambda_r(i) =
\begin{cases}
\lambda_{\text{enc}}, & 0 \le i \le 13 \quad (\text{shallow UNet encoder}), \\
0, & 14 \le i \le 43 \quad (\text{forgotten deep encoder, middle, and early decoder}), \\
\lambda_{\text{dec}}, & 44 \le i \le 69 \quad (\text{UNet decoder}).
\end{cases}
\label{eq:forgetting}
\end{equation}
Because encoder representations primarily encode spatial layout whereas decoder representations govern local appearance, texture, and identity, setting $\lambda_{\text{enc}} = 0.2$ and $\lambda_{\text{dec}} = 0.9$ grants geometric freedom for non-rigid edits while retaining crisp subject fidelity.

\subsection{Noised-Latent Initialization and Per-Token Text Projection}
\label{sec:sampling}

To preserve pixel-aligned geometry in unedited regions without relying on heavy auxiliary edge detectors, we initialize the reverse sampling from a noised latent $X_{t_P}$ of the source image at timestep $t_P = (1 - \lambda_P) T$, where $T$ is the total number of sampling steps and $\lambda_P \in [0, 1)$ controls prior retention:
\begin{equation}
X_{t_P} = \sqrt{\bar{\alpha}_{t_P}}\, X_0 + \sqrt{1 - \bar{\alpha}_{t_P}}\, \epsilon,
\qquad \epsilon \sim \mathcal{N}(0, \mathbf{I}),
\label{eq:noised_latent}
\end{equation}
where $\bar{\alpha}_{t_P}$ denotes the cumulative noise-schedule factor at step $t_P$. Reverse denoising proceeds from $t = t_P$ down to $1$ using SDXL's micro-conditioning inputs (\texttt{text\_embeds} and \texttt{time\_ids}) together with an edited text embedding $e_{\text{edit}}$.

For each token position along the embedding dimension, we decompose the target prompt embedding $e_{\text{tgt}} \in \mathbb{R}^{L \times 2048}$ into its component aligned with the unit-normalized source embedding $\hat{e}_{\text{src}} = e_{\text{src}} / (\|e_{\text{src}}\|_2 + \varepsilon)$ and its orthogonal edit residual:
\begin{equation}
e_{\parallel} = \langle e_{\text{tgt}}, \hat{e}_{\text{src}} \rangle \hat{e}_{\text{src}},
\qquad
e_{\perp} = e_{\text{tgt}} - e_{\parallel},
\qquad
e_{\text{edit}} = \alpha_{\parallel} e_{\parallel} + \alpha_{\perp} e_{\perp}.
\label{eq:projection}
\end{equation}
Operating per token prevents padding positions from skewing sequence-wide dot products, while decoupling $\alpha_{\parallel}$ and $\alpha_{\perp}$ enables independent control over semantic preservation and novel edit strength.

\section{Experiments}

\subsection{Benchmark and Implementation Details}

\textbf{Benchmark.} We evaluate all methods on \textbf{TEdBench} \citep{imagic}, a benchmark for complex text-guided real image editing spanning non-rigid action changes, pose manipulations, object insertions, replacements, and stylistic edits across diverse subjects and scenes.

\textbf{Default Hyperparameters.} Unless varied in ablations, Forgedit-XL uses SDXL \citep{podell2023sdxl} with 30 DDIM sampling steps, classifier-free guidance \citep{Ho2022ClassifierFreeDG} scale $4.0$, training weight $\lambda_r = 1.0$ across blocks $[0:70]$, inference forgetting weights $\lambda_{\text{enc}} = 0.2$ on $[0:14]$, $\lambda_r = 0.0$ on $[14:44]$, and $\lambda_{\text{dec}} = 0.9$ on $[44:70]$, and noised-latent prior strength $\lambda_P = 0.3$ (starting denoising at $t_P = 0.7 T$).

\subsection{Quantitative Comparison}

We evaluate automatic metrics capturing target prompt alignment (CLIP text-image similarity \citep{clip}), subject), reference image consistency (LPIPS \citep{lpips}), image quality (FID \citep{fid}) summarized in Table~\ref{tab:tedbench_quant}.  We compare \textbf{Forgedit-XL} against six representative baselines covering both optimization-based diffusion editors and frontier multimodal editing models: DreamBooth \citep{DBLP:conf/cvpr/RuizLJPRA23}, Imagic \citep{imagic}, Fast Imagic \citep{fastimagic} Nano Banana Pro \citep{gemini3pro}, where our Forgedit-XL achieves SoTA performance.

\begin{table*}[!htb]
\centering
\caption{Quantitative comparison on TEdBench \citep{imagic}.}
\label{tab:tedbench_quant}
\begin{tabular}{lccc}
\toprule
Method & CLIP Score $\uparrow$ & LPIPS Score $\downarrow$ & FID Score $\downarrow$ \\
\midrule
DreamBooth \citep{DBLP:conf/cvpr/RuizLJPRA23} & 0.574 & 0.575 & 10.317 \\
Imagic \citep{imagic} & 0.748 & 0.537 & 8.353 \\
Fast Imagic \citep{zhang2023forgedit} & 0.771 & 0.534 & 7.071 \\
Nano Banana Pro & 0.799 & 0.574 & \textbf{5.770} \\
\midrule
\textbf{Forgedit-XL (ours)} & \textbf{0.807} & \textbf{0.502} & 7.308 \\
\bottomrule
\end{tabular}
\end{table*}

\subsection{Qualitative Comparison}

\begin{figure*}[!ht]
  \centering
  \includegraphics[width=1\linewidth]{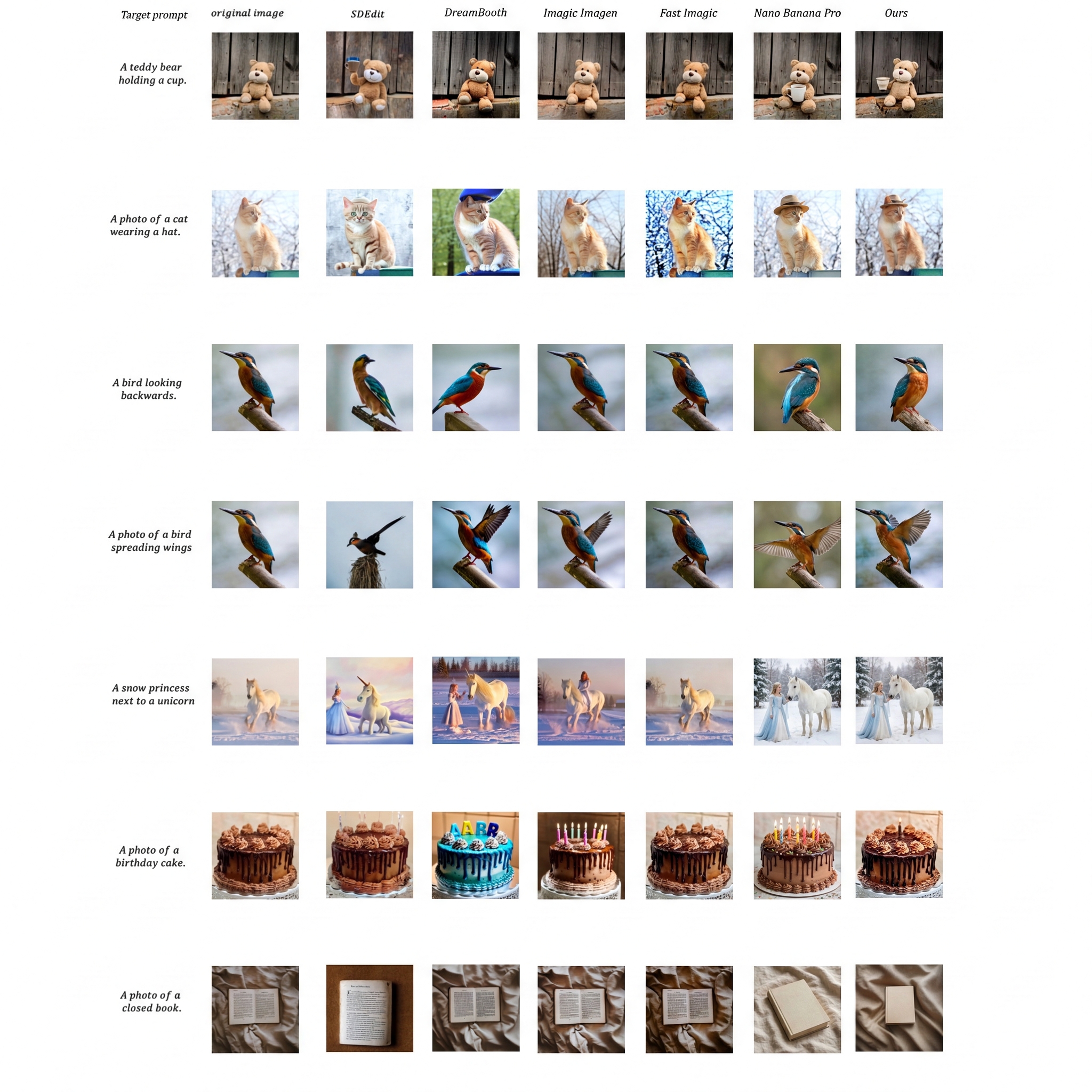}
  \caption{Compare with state-of-the-art image editing models.}
  \label{fig:compare}
\end{figure*}

In Figure \ref{fig:compare}, we compare our Forgedit-XL with DreamBooth, Imagic Imagen, Fast Imagic, and Nano Banana Pro, where our Forgedit-XL demonstrate state-of-the-art performance in zero-shot manner.

\section{Conclusion}

We have introduced \textbf{Forgedit-XL}, an improved version of Forgedit based on SDXL for efficient image editing. The model incoporated a lightweight adapter structure, which was trained on 13 million data for general image reconstruction and tackled overfitting via UNet Disentanglement. Forgedit-XL achieves state-of-the-art performance on TEBench.

\bibliography{neurips}
\bibliographystyle{unsrtnat}

\end{document}